\documentclass[sigconf,nonacm]{acmart}

\usepackage{booktabs}
\usepackage{enumitem}
\usepackage{amsmath}

\usepackage{amssymb}
\usepackage{multirow}
\usepackage{tikz}
\usetikzlibrary{arrows.meta,positioning,calc,shapes.geometric}
\usepackage{fontawesome5}

\AtBeginDocument{%
  \providecommand\BibTeX{{\normalfont B\kern-0.5em{\scshape i\kern-0.25em b}\kern-0.8em\TeX}}}
\newcommand{\yes}{\checkmark}

\setcopyright{none}
\renewcommand\footnotetextcopyrightpermission[1]{}

\begin{document}

\title[DomainXiom: Auditable LLM Benchmarks for Closed Domains]{DomainXiom:
Auditable LLM Benchmarks for Closed Domains\\
via Grounded Generation and Expert Interaction}

\author{Donghyun Yoon}
\affiliation{%
  \institution{Korea Advanced Institute of Science and Technology}
  \city{Daejeon}\country{Republic of Korea}}
\email{tloveu49@kaist.ac.kr}

\author{Juneyoung Ro}
\affiliation{%
  \institution{Korea Advanced Institute of Science and Technology}
  \city{Daejeon}\country{Republic of Korea}}
\email{juneyoung.ro@gmail.com}

\author{Jisoo Yun}
\affiliation{%
  \institution{Jpexstudio}
  \country{Republic of Korea}}
\email{captain@jpexstudio.com}

\author{Minwoo Jeong}
\affiliation{%
  \institution{Korea Advanced Institute of Science and Technology}
  \city{Daejeon}\country{Republic of Korea}}
\email{minwoo5003@kaist.ac.kr}

\renewcommand{\shortauthors}{Yoon et al.}

\begin{abstract}
Organizations that deploy large language models (LLMs) on their own
documents need benchmarks built from those documents. Public benchmarks do
not cover them, domain experts are scarce, and the resulting dataset must
withstand audit. The standard recipe generates question-answer (QA) pairs
from retrieved passages and filters them with an LLM judge. In this setting
it cannot abstain when the retrieved evidence is insufficient, discards
borderline items without human review, reduces expert review to a binary
verdict, and verifies items in isolation. We present \textbf{DomainXiom}, a
construction pipeline that answers each limitation with one element: a
sufficiency check before generation; nine automatic checks that route each
candidate to acceptance, rejection, or expert review; an expert interface
that measures every edit and requires a substantive one on free-form
answers; and a dataset-level check. The pipeline records check results and
expert actions so that the delivered benchmark can be audited. Deployed on
a 59-million-character Korean defense corpus, it delivered 2{,}100 items
(1{,}378 generated, 722 paraphrases), filled all 45 category quotas, and had
every item reviewed by a domain expert at about one expert-minute per item.
We found no evidence that retrieval-side metrics predict item yield.
Automatic checks and experts rarely flagged the same items. And the dataset-level check found defects
that no item-level check can observe and that had survived full expert
review, among them a skewed answer key:
repairing it moved the accuracy of both evaluated models by nearly twice
the gap between them, while the gap itself did not move.
\end{abstract}

\ccsdesc[500]{Information systems~Retrieval tasks and goals}
\ccsdesc[500]{Computing methodologies~Natural language processing}
\ccsdesc[300]{Human-centered computing~Empirical studies in collaborative and social computing}
\keywords{benchmark construction, retrieval-augmented generation,
abstention, LLM-as-a-judge, expert annotation, data quality}
\maketitle

\section{Introduction}
\label{sec:intro}

LLMs are moving into specialized, high-stakes domains, and deploying them
there requires evaluation on the domain's own tasks
\citep{chang2024survey,singhal2023clinical}. Public benchmarks such as MMLU
and LegalBench \citep{hendrycks2021mmlu,guha2023legalbench} are built from
public sources. They do not cover an institution's own documents, are
exposed to training-data contamination
\citep{sainz2023contamination,white2024livebench}, and carry enough labeling
errors to change rankings on the affected subjects \citep{gema2024mmlu}. For an organization's own
corpus, the standard recipe segments the documents, generates grounded QA
pairs from retrieved passages
\citep{filice2025datamorgana,lin2025scirgen}, and
filters the output with an LLM judge \citep{zheng2023judge,liu2023geval}.

In a closed domain, this recipe fails in four ways. \emph{(i)~It cannot
abstain.} Filtering happens after generation, so when the retrieved evidence
is insufficient, the generator fabricates an answer and the filter can only
discard it. \emph{(ii)~Borderline items are discarded.} The scores may be
continuous, but the decision uses a single threshold: an item just below it
is dropped like a malformed one, and no one who could resolve the ambiguity
ever sees it. \emph{(iii)~Expert review is a binary verdict.} Where experts
take part at all, they verify a sample to calibrate the judge. The interface
records their verdict but not what they did, so neither effort nor
consistency can be measured. \emph{(iv)~Checks are item-level.} Inspecting
items in isolation cannot reveal a dataset-wide defect, such as an answer
key that favors one option \citep{zheng2024selectionbias}. The result is a
benchmark that cannot be audited in the settings that require an audit.

Section~\ref{sec:related} sets these gaps against prior work
(Table~\ref{tab:position}) and derives three research questions: whether
retrieval-side metrics predict usable items (RQ1), how complementary the
three verification scopes are (item-level checks, expert review, and
dataset-level checks; RQ2), and how large construction-induced effects
are relative to the model differences a benchmark measures (RQ3). We present
DomainXiom, a pipeline designed to close the four gaps, and we examine the
three questions in one end-to-end deployment. Our contributions are:
\begin{enumerate}[leftmargin=1.4em,itemsep=1pt,topsep=2pt,parsep=0pt]
\item \textbf{A construction pipeline with abstention, three-way filtering,
and measured expert interaction.} A judge checks evidence sufficiency
before generation, and abstentions do not consume the category quota; nine
checks route each candidate to accept, reject, or expert review with a
stored reason; experts interact with every item through an interface that
measures each edit and requires a substantive one on free-form answers; a
dataset-level check closes the pipeline (\S\ref{sec:method}).
\item \textbf{A full deployment in a closed domain.} On 583 documents
(59M characters), the pipeline delivered 2{,}100 items across 45
categories at 1.02 expert-minutes per item; 339 delivered items (16\%) were
recovered in a second pass (\S\ref{sec:results}).
\item \textbf{Three findings on retrieval-grounded construction.}
We found no evidence that retrieval-side metrics predict usable items; the
three verification scopes rarely flagged the same item; and one construction
defect moved accuracy by nearly twice the gap between the evaluated models,
a gap that is not significant before or after the repair
(\S\ref{sec:results}).
\end{enumerate}

\begin{table}[t]
\caption{Closest construction frameworks: abstention before writing,
three-way filtering, the share or sample of items a domain expert reviews,
an edit record, and a dataset-level check. Dash: not reported.}
\label{tab:position}\footnotesize\setlength{\tabcolsep}{4pt}
\begin{tabular*}{\columnwidth}{@{\extracolsep{\fill}}lccccc@{}}
\toprule
Framework & Abstain & 3-way & Expert & Edit record & Dataset \\
\midrule
DataMorgana \citep{filice2025datamorgana} & --- & --- & 0\% & --- & --- \\
BenchMaker \citep{yuan2025benchmaker} & --- & --- & 80 items$^{a}$ & --- & --- \\
ScIRGen \citep{lin2025scirgen} & --- & --- & 100 items & --- & --- \\
DoRA \citep{doan2026specialist} & --- & --- & 50 items (4\%) & --- & --- \\
LiveBench \citep{white2024livebench} & N/A & N/A & N/A & N/A & cont.$^{b}$ \\
\midrule
\textbf{DomainXiom (ours)} & \yes & \yes & \textbf{100\%} & \yes & \yes \\
\bottomrule
\multicolumn{6}{@{}l}{\scriptsize $^{a}$Checked by the authors, not domain experts. $^{b}$Contamination refresh only.}\\
\end{tabular*}
\end{table}

\section{Related Work}
\label{sec:related}

\textbf{Benchmark construction with LLMs.} DataMorgana
\citep{filice2025datamorgana} controls the distribution of question and user
types, ScIRGen \citep{lin2025scirgen} generates 61K scientific QA pairs and
filters answers by perplexity shift, and BenchMaker
\citep{yuan2025benchmaker} removes humans entirely at a fraction of a cent
per sample. The closest work, DoRA \citep{doan2026specialist}, builds a
retrieval-augmented generation (RAG) benchmark from 40 defense documents
with a natural language inference (NLI) prefilter and a weighted quality
score. All follow generate-then-filter: none abstains before
generation, and none routes borderline items to a human reviewer (gaps~i
and~ii). DoRA selects its retriever by Hit@$k$ and Recall@$k$, but none of
these systems reports whether retrieval metrics predict usable items.
Sufficient Context \citep{joren2025sufficient} judges whether retrieved
evidence suffices, and Self-RAG \citep{asai2024selfrag} critiques passage
relevance and answer support, both at inference time; we use a sufficiency
signal at construction time, before an item is written.
\textbf{RQ1}: To what extent do retrieval-side metrics (answer coverage and
judged evidence sufficiency) predict downstream item yield, and what
explains the divergence?

\textbf{Experts in benchmark construction.} DoRA has four experts score 50 of its
1{,}259 test items to calibrate its judge, ScIRGen has experts label 100
items to validate its filter, BenchMaker has its authors check 80 items,
ARES \citep{saadfalcon2024ares} calibrates judges on a few hundred human
labels, and ExpertQA \citep{malaviya2024expertqa} has experts write the
questions and revise model answers, keeping the text before and after
revision. In the construction pipelines, experts produce verdicts on a
sample, and none measures how much an expert changes
(gap~iii). The relation between automatic checks and expert judgment
therefore remains unmeasured. \textbf{RQ2}: How complementary are automatic
item-level checks, expert review, and dataset-level checks in the defects
they detect, and at what expert cost?

\textbf{Benchmark validity and audits.} By re-annotating 5{,}700 MMLU items,
MMLU-Redux \citep{gema2024mmlu} estimated a 6.5\% error rate that changes rankings on error-heavy subjects,
\citet{bean2025construct} reviewed 445 benchmarks and found validity
weaknesses in almost all of them, and TRUE \citep{dewan2026true} makes LLM
relevance judgments reproducible with rubrics. Sensitivity to option position in
multiple-choice evaluation is also documented
\citep{zheng2024selectionbias}, but as a model property, not as a
construction defect. These audits are external, post hoc, and item-level,
which leaves gap~iv open. \textbf{RQ3}: How large are construction-induced
effects relative to the model differences the benchmark is meant to measure,
and do they change rankings or only scores?

\section{The DomainXiom Pipeline}
\label{sec:method}

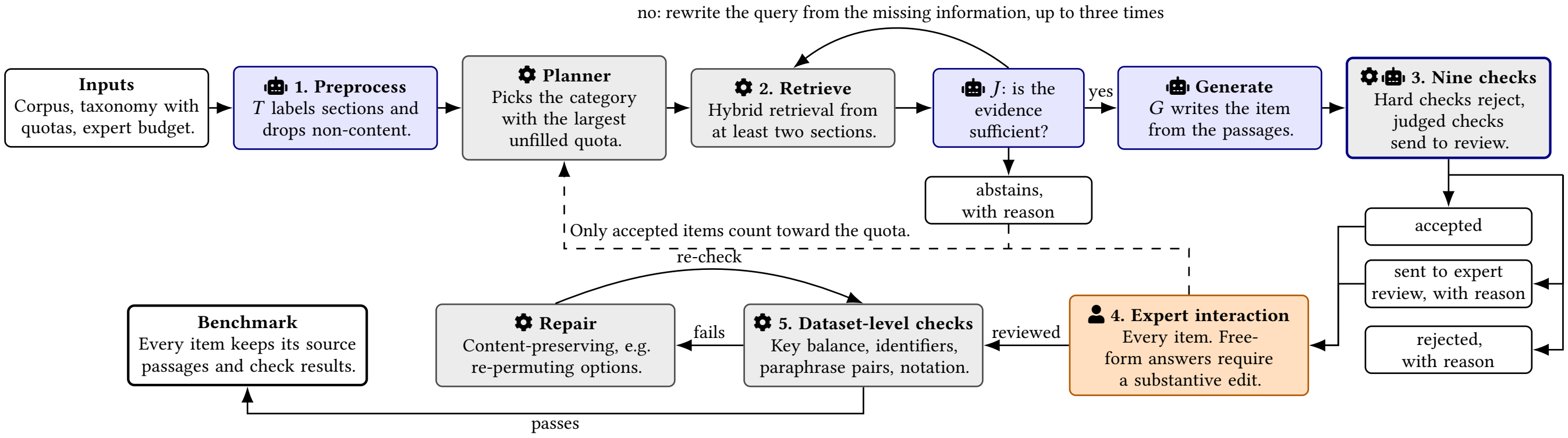
\begin{figure*}[t]\centering
\begin{tikzpicture}[x=1cm,y=1cm, font=\scriptsize, >=Latex, line width=0.5pt,
  box/.style={draw, rounded corners=2pt, align=center, inner sep=3pt,
    text width=2.1cm, minimum height=0.8cm, fill=white},
  llm/.style={box, fill=blue!10, draw=blue!50!black},
  rule/.style={box, fill=gray!15, draw=gray!60!black},
  human/.style={box, fill=orange!25, draw=orange!70!black},
  dec/.style={llm, text width=1.5cm, minimum height=0.7cm},
  res/.style={draw, rounded corners=2pt, align=center, inner sep=2pt,
    text width=1.75cm, minimum height=0.42cm, fill=white},
  wide/.style={text width=2.5cm},
  back/.style={dashed}]
\node[box] (in) at (0,0) {\textbf{Inputs}\\ Corpus, taxonomy with quotas, expert budget.};
\node[llm] (s1) at (2.6,0) {\faRobot~\textbf{1. Preprocess}\\ $T$ labels sections and drops non-content.};
\node[rule] (plan) at (5.2,0) {\faCog~\textbf{Planner}\\ Picks the category with the largest unfilled quota.};
\node[rule] (s2) at (7.8,0) {\faCog~\textbf{2. Retrieve}\\ Hybrid retrieval from at least two sections.};
\node[dec] (J) at (10.25,0) {\faRobot~$J$: is the evidence sufficient?};
\node[llm] (gen) at (12.65,0) {\faRobot~\textbf{Generate}\\ $G$ writes the item from the passages.};
\node[rule, draw=blue!50!black, line width=0.8pt] (s3) at (15.25,0) {\faCog\,\faRobot~\textbf{3. Nine checks}\\ Hard checks reject, judged checks send to review.};
\draw[->] (in) -- (s1); \draw[->] (s1) -- (plan); \draw[->] (plan) -- (s2);
\draw[->] (s2) -- (J);
\draw[->] (J) -- node[above, inner sep=2pt] {yes} (gen);
\draw[->] (gen) -- (s3);
\draw[->] (J.north) to[bend right=38] node[above, inner sep=2pt] {no: rewrite the query from the missing information, up to three times} (s2.north);
\node[res] (abs) at (10.25,-1.05) {abstains, with reason};
\draw[->] (J.south) -- (abs.north);
\node[res] (acc) at (15.25,-1.35) {accepted};
\node[res] (flg) at (15.25,-2.0) {sent to expert review, with reason};
\node[res] (rej) at (15.25,-2.75) {rejected, with reason};
\draw[->] (s3.south) -- (acc.north);
\draw ($(s3.south)+(0,-0.18)$) -- ++(1.3,0) coordinate (bus);
\draw[->] (bus) |- (flg.east);
\draw[->] (bus) |- (rej.east);
\node[human, wide] (s4) at (12.3,-2.7) {\faUser~\textbf{4. Expert interaction}\\ Every item. Free-form answers require a substantive edit.};
\node[rule, wide] (s5) at (8.6,-2.7) {\faCog~\textbf{5. Dataset-level checks}\\ Key balance, identifiers, paraphrase pairs, notation.};
\node[rule, wide] (rep) at (5.1,-2.7) {\faCog~\textbf{Repair}\\ Content-preserving, e.g.\ re-permuting options.};
\node[box, wide, line width=0.8pt] (bench) at (1.6,-2.7) {\textbf{Benchmark}\\ Every item keeps its source passages and check results.};
\draw[->] (acc.west) -- ++(-0.3,0) |- (s4.east);
\draw[->] (flg.west) -- ++(-0.3,0) |- (s4.east);
\draw[->] (s4) -- node[above, inner sep=2pt] {reviewed} (s5);
\draw[->] (s5) -- node[above, inner sep=2pt] {fails} (rep);
\draw[->] (rep.north) to[bend left=22] node[above, inner sep=2pt] {re-check} (s5.north);
\draw[->] (s5.south) -- ++(0,-0.3) -| node[pos=0.25, below, inner sep=2pt] {passes} (bench.south);
\draw[back,->] (s4.north) -- (12.3,-1.6) -- (5.2,-1.6) -- (plan.south);
\draw[back] (abs.south) -- (10.25,-1.6);
\node[align=center, inner sep=1pt, above] at (7.2,-1.55) {Only accepted items count toward the quota.};
\end{tikzpicture}
\caption{The DomainXiom pipeline. Block color marks who acts: \faRobot~blue,
an LLM; \faCog~gray, a deterministic rule; \faUser~orange, a domain expert.
Solid arrows carry items; dashed arrows carry accepted counts back to the
planner.}
\label{fig:pipeline}
\end{figure*}

The pipeline takes three inputs: a document corpus, a taxonomy whose
categories (subdomain $\times$ capability $\times$ question format $\times$
difficulty) carry target quotas, and an expert budget. It is designed to
output a benchmark in which every item records its source passages and the
result of every check. Figure~\ref{fig:pipeline} shows the five stages.
Three sizes of one commercial model family each take one role: the largest
is the generator $G$, the middle one the judge $J$, and the smallest the
labeling model $T$. No model judges its own output.

\subsection{Preprocessing}
\label{sec:prep}
Stage~1 in Figure~\ref{fig:pipeline} converts documents into labeled
sections. We run optical character recognition (OCR) on the documents, strip
boilerplate with deterministic rules, split the text into sections,
normalize Sino-Korean script, and mask personal information. The small model
$T$ then labels each section once with its topic and capability.
Non-content sections (indexes, tables of contents, and administrative pages)
are not used as seeds.

\subsection{Planning, Retrieval, and Generation with a Sufficiency Check}
\label{sec:gen}
Stage~2 in Figure~\ref{fig:pipeline} spans four blocks. The planner selects
the category with the largest unfilled share of its quota and issues a
generation request. Retrieval is hybrid: dense-embedding and BM25 rankings
are merged by reciprocal rank fusion, and the passages come from at least
two different sections. Before any item is written, $J$ reads the retrieved
passages at temperature zero and returns a sufficiency verdict for the
requested format, a confidence, and the missing information. $J$ returns no
answer, so it cannot shape the item's content. If the verdict is
insufficient, the pipeline rewrites the query from the missing information
and retries up to three times; if the evidence is still insufficient, the
attempt \emph{abstains}. If the verdict is sufficient, $G$ writes the item
from the passages and two gold exemplars from the same category.

If abstentions counted against the category quota, coverage would fall with
the abstention rate. DomainXiom counts only accepted items (dashed arrows
in Figure~\ref{fig:pipeline}), so an abstention costs
an attempt but not coverage. The loop reaches the target unless a category
abstains on every attempt (12 per request), and none did.

\begin{table}[t]
\caption{The nine automatic checks in execution order. Check 5 averages
faithfulness, answer relevancy, and context precision. Failed: candidates
failing among the 532 with retained records (7--8: numeric only).}
\label{tab:gates}\footnotesize\setlength{\tabcolsep}{3.5pt}
\begin{tabular*}{\columnwidth}{@{\extracolsep{\fill}}clllr@{}}
\toprule
\# & Check & Instrument / threshold & On fail & Failed \\
\midrule
1 & Schema integrity & deterministic parse & reject & 12 \\
2 & Duplication & Jaccard $\ge.90$ or cosine $\ge.88$ & reject & 5 \\
3 & Relevance and objectivity & judge: relevant $=$ objective $=$ 1 & reject & 58 \\
4 & Contamination & 13-gram overlap with corpus & review & 22 \\
5 & Faithfulness & three judge scores, mean $\ge.85$ & review & 224 \\
6 & Answerable without context & judge answers blind & review & 20 \\
7 & Arithmetic & $|\Delta|<10^{-6}$ & review & N/A \\
8 & Numeric self-consistency & 5 re-solves, plurality $\ge.60$ & review & N/A \\
9 & Grounding & faithfulness $\ge.5$ or cosine $\ge.6$ & review & 49 \\
\bottomrule
\end{tabular*}
\end{table}

\subsection{Nine Checks and Three Outcomes}
\label{sec:filter}
Stage~3 in Figure~\ref{fig:pipeline} passes each candidate through nine
checks in order of cost; Table~\ref{tab:gates} gives the instrument and
threshold of each. Check~2 compares the candidate
with delivered and gold items. An item fails check~6 if the judge can answer
its question without the passages. Check~7 recomputes the numeric result and
compares it with the answer. An item passes check~9 if faithfulness alone is
at least $.5$ or its answer embeds close to a passage.

Checks 1--3 are \emph{hard}: a failure is taken as unambiguous, and the item is
\emph{rejected}. Checks 4--9 are \emph{judged}: a borderline score marks an
ambiguity that a domain expert can resolve, so the item is \emph{sent to
expert review} together with its check record. An item that passes all nine
checks is \emph{accepted}. Numeric items skip the overlap-based checks 5 and 9 and
rely on checks 7 and 8 instead. A judge output that fails to parse is treated as a
judge fault rather than an item defect, and the item passes that check: 18 of the 532 candidates with retained records passed check~3
this way, and 4 were accepted.

Check~4 and the pre-injected gold set guard against copying from the corpus
into items, and canary strings make future leakage detectable
\citep{carlini2019secretsharer}. We did not test whether the evaluated
models were exposed to the public corpus during pretraining
(\S\ref{sec:disc}).

\textbf{Paraphrases.} After stage~3, $G$ rewrites the question (and the
distractors) of an accepted item while holding the answer fixed. A
paraphrase goes through checks 1--2 and an answer-preservation comparison. It
inherits the parent's other check results and a suffixed identifier, and it
enters stage~4 like any other item.

\subsection{Expert Interaction with Measured Edits}
\label{sec:review}
Stage~4 in Figure~\ref{fig:pipeline} is the only block in which a person
acts. Seven domain experts reviewed all 2{,}100 items through a
purpose-built interface, in disjoint, category-stratified slices of 300. The
central rule is that approval alone is not evidence of review. On multi-step
items, an expert must make a substantive edit to the answer before
submitting. On short-answer and multiple-choice items,
the edit is optional but is measured in the same way. The interface computes
the edit ratio (based on the longest common subsequence) at every keystroke,
shows an inline diff, and assigns one of four tiers: \textit{none}
(blocked), \textit{trivial} (below 5\%, flagged to an
administrator), \textit{ok}, or \textit{good} (30\% or more).

Experts also tag issues using a fixed vocabulary of seven tags; they cannot
change taxonomy labels. Every submission writes an immutable record (diff,
edit ratio, actor, and timestamp), and a console shows per-expert statistics
in real time.

\subsection{Dataset-Level Checks and Repair}
\label{sec:audit}
Stage~5 in Figure~\ref{fig:pipeline} verifies four properties that no
item-level check can observe: balance of answer-key positions (a $\chi^2$
test against the uniform distribution), identifier integrity, completeness
of paraphrase pairs, and consistency of answer notation. A failed check
triggers the Repair block, which applies a content-preserving fix such as
re-permuting the options, and the dataset is re-checked.

\section{Deployment and Results}
\label{sec:results}

\textbf{Setup.} We evaluated DomainXiom end to end on one case, Korean
defense doctrine. The case comprises 583 public, unclassified documents
(59M characters), a 45-category taxonomy, a target of 2{,}100 items, and
seven serving officers as reviewers. The organization, the corpus, and the
evaluated systems are withheld under a non-disclosure agreement. The evaluated systems appear as \textsc{Model~A} and \textsc{Model~B},
open-weight LLMs with about 100B and 236B parameters. Two production campaigns ran under the same
checks. The second campaign logged 1{,}538 candidates in 55 batches.
Item-level records survive only for 532 candidates in its first 16
batches; for the later batches, only batch-level counts remain. Those early
batches accepted 20.3\% of their logged candidates at run time, against
28.4\% overall, and 40.6\% (216 of 532) once the schema re-check was
applied. The subset is not a random sample, so it indicates direction
rather than magnitude.
Table~\ref{tab:stats} reports the results of every stage in pipeline order.

\begin{table}[h]
\caption{Per-stage results of the deployed run, in pipeline order.}
\label{tab:stats}\footnotesize\setlength{\tabcolsep}{4pt}
\begin{tabular*}{\columnwidth}{@{\extracolsep{\fill}}lr@{}}
\toprule
Quantity & Value \\
\midrule

Corpus (documents / characters) & 583 / 59M \\

\multicolumn{2}{@{}l}{\textit{Stage 3: nine checks, three outcomes}}\\
Candidates through the nine checks (2nd campaign) & 1{,}538 \\
\quad accepted / expert review / rejected & 28.4 / 49.2 / 22.4\% \\
Accepted, 2 campaigns: first pass / expert screen / re-screen & 1{,}026 / 196 / 89 \\
Pool: campaigns / ablation runs / schema re-check / targeted & 1{,}311 / 123 / 68 / 39 \\

Check 5: non-numeric items at faithfulness $\ge.85$ (mean) & 97.6\% (.944) \\
Checks 7, 8: passes among numeric items reaching each & 352/353 / 311/311 \\
\multicolumn{2}{@{}l}{\textit{Stage 4: expert interaction}}\\
Expert coverage / expert-minutes per item & 100\% / 1.02 \\

\multicolumn{2}{@{}l}{\textit{Stage 5: dataset-level checks}}\\
Defects found after full expert review & $\ge$47 (2.24\%) \\
Answer-key position-four share before / after repair & 3.6\% / 25.0\% \\
\multicolumn{2}{@{}l}{\textit{Output}}\\
Delivered: generated (of 1{,}541) / paraphrases (of 821) & 1{,}378 / 722 \\
\quad delivered items recovered by the second pass & 339 (16.1\%) \\
Delivered items / categories at target & 2{,}100 / 45 of 45 \\
\bottomrule
\end{tabular*}
\end{table}

\textbf{Deployment outcome.} In the logged campaign, the nine checks
accepted 28.4\% of the 1{,}538 candidates, sent 49.2\% to expert review, and
rejected 22.4\% (Table~\ref{tab:stats}). Over both campaigns, a second pass
recovered 353 items. One domain expert screened the review queue and
promoted 196 items (expert screen). A further 157 items returned from
the rejected pool: 89 after the relevance rubric of one subdomain was
relaxed (re-screen) and 68 after a schema bug was fixed (schema re-check). All 353 items then went through expert interaction. For
comparison, accuracy (\textsc{Model~A}/\textsc{Model~B}) was 94.9/93.2\% on promoted items
and 81.4/73.9\% on restored items, against 83.6/81.6\% on first-pass items. Because only
accepted items count toward the quota, all 45 categories reached their
targets. Table~\ref{tab:stats} gives the pool and the delivered split.

\textbf{RQ1: Retrieval-side metrics and item yield.} In neither of two analyses
did we find evidence that a retrieval-side metric predicts yield. First,
Table~\ref{tab:ablation} compares three section-splitting policies with
everything else held fixed. Markup-block splitting retrieves best (cov@5 of
$.775$) but yields only 9/40 usable items. The deployed top-heading policy
retrieves less than half as well ($.350$) yet yields 14/40 with no
abstentions. The yield gap is not significant at $n{=}40$ (Fisher's exact
test, $p{=}.323$); only the abstention gap between top-heading and
all-headings splitting ($0/40$ vs.\ $6/40$) is ($p{=}.026$). Second, for
the 523
retained candidates whose sufficiency record stores a coverage value, the judge's evidence
coverage was 64.1\% for accepted candidates and 65.9\% for the others, which
gives it no discriminative value (area under the ROC curve, AUC, of $.46$).
The acceptance rate was 42--44\% in every coverage band below 80\% and 29\%
above it. With a single run at $n{=}40$ and a non-random subset, we read
both results as directional, not as effect sizes. We hypothesize that
coverage and generation measure different things. Coverage counts answer tokens wherever they occur, so finer
splitting raises it by scattering the answer across short fragments.
Generation, in contrast, needs the question, the evidence, and the answer in
one coherent passage, and the same splitting breaks that passage apart.

\begin{table}[t]
\caption{Section-splitting ablation (300 documents, $n{=}40$ per condition,
one run). cov@5: gold-answer token recall in the top five passages. Bold:
deployed.}
\label{tab:ablation}\footnotesize
\begin{tabular*}{\columnwidth}{@{\extracolsep{\fill}}lrrr@{}}
\toprule
Splitting & cov@5$\uparrow$ & Usable items$\uparrow$ & Abstentions$\downarrow$ \\
\midrule
all headings & .100 & 9/40 & 6/40 \\
\textbf{top heading} & .350 & \textbf{14/40} & \textbf{0/40} \\
markup block & \textbf{.775} & 9/40 & 0/40 \\
\bottomrule
\end{tabular*}
\end{table}

\textbf{RQ2: Complementarity of the three verification scopes.} The three scopes rarely
flagged the same item, and only expert review has a per-item cost. The
interaction record (35.7 expert-hours) shows that compliance followed
enforcement: experts edited the answer in 373/373 cases where an
edit was mandatory, but in only 11.5\% and 3.1\% of cases where it was
optional. Experts tagged 18.5\% of all items (49.3\% of multi-step items),
28 of them as factual errors. On 529 paraphrase pairs reviewed by the same
expert, the tagging had a test--retest $\kappa$ of $.76$. Edit rates differed by a
factor of 4.4 across experts. Two experts submitted at median intervals of
2--3 seconds, against 33--51 seconds for the others; an approval-only
interface would have hidden this. These two fast slices tagged 2.0\% and
7.7\% of their items; they were flagged on the console but not re-reviewed
(one submission per item).

Expert flags rarely coincided with flags from the automatic checks. On the 296 items
that can be joined to check records, experts flagged 27 items that the
checks had passed, the checks flagged 3 items that experts passed, and no
item was flagged by both ($\kappa$ is uninformative at a machine-positive
rate of 1\%). Among 184 delivered items that had passed every check,
experts still flagged 8.7\% (12.6\% outside the two fast slices). The flag
rate fell as the faithfulness margin grew, from 14.3\% below $.90$ to 6.5\%
above $.95$ (AUC $.61$), so part of the divergence reflects threshold
calibration rather than independence. Finally, after 100\% expert coverage,
the dataset-level check found at least 47 defects (2.24\%), among them a
skewed answer key, at no expert cost. The scopes measure different
properties, so this shows non-redundancy, not independence.

\begin{table}[t]
\caption{Accuracy (\%) of the two models on the delivered benchmark,
before and after the answer-key repair. $p$: two-sided exact McNemar,
uncorrected. Overall and paraphrase consistency are the pre-declared
primary endpoints. Before repair, two items later replaced from the
reserve are absent ($n{=}2098$).}
\label{tab:eval}\footnotesize\setlength{\tabcolsep}{4pt}
\begin{tabular*}{\columnwidth}{@{\extracolsep{\fill}}lrrrr@{}}
\toprule
Slice & \textsc{A} & \textsc{B} & A$-$B & $p$ \\
\midrule
Overall, before repair ($n{=}2098$) & 79.31 & 77.79 & 1.53 & .058 \\
Overall, after repair ($n{=}2100$) & 82.10 & 80.57 & 1.53 & .053 \\
Paraphrase consistency (530) & 92.45 & 89.06 & 3.39 & .044 \\
\midrule
Multiple choice, before repair (1141) & 84.22 & 81.51 & 2.72 & .017 \\
Multiple choice, after repair (1141) & 89.31 & 86.59 & 2.72 & .013 \\
Short answer (584) & 72.77 & 72.43 & 0.34 & .901 \\
Multi-step (375) & 74.67 & 74.93 & $-$0.26 & 1.00 \\
Numeric (430) & 97.21 & 95.58 & 1.63 & .210 \\
\bottomrule
\end{tabular*}
\end{table}

\textbf{RQ3: Construction-induced effects and model differences.} One construction
defect changed both models' absolute scores by nearly twice the gap between
them, while the gap itself did not move; such a shift matters wherever a
score is read against a pass threshold. Table~\ref{tab:eval} evaluates
both models before and after the dataset-level repair. Among the
1{,}097 multiple-choice items that stored the key as a position, the
delivered answer key placed the correct option in position four only 39
times. On the 2{,}098 items evaluated in both states, re-permuting all
options moved both models by $+2.76$ points overall
($+5.08$ on multiple choice). Each model gained a net 58 items, which
leaves the 1.53-point gap unchanged. The repair also separated a benchmark artifact
from a model property. \textsc{Model~A}'s share of
first-option answers fell from 39.8\% to 29.8\%, yet after the repair it
still scores 95.8\% when the key is in position one and 84.9\% when it is in
position four. \textsc{Model~B} is flat (85.6--88.1\%). The
gap favors the smaller model, but under the Holm--Bonferroni correction it
is not significant before or after the repair, so the benchmark does not
separate the two systems in either state; numeric items sit near ceiling
(95--97\%).

\section{Conclusion and Limitations}
\label{sec:disc}

DomainXiom makes the generate-then-filter recipe auditable by adding four
elements: a sufficiency check before generation, three-way routing, measured
expert review, and a dataset-level check. The deployment addressed the
three questions of Section~\ref{sec:related}. We found no
evidence that retrieval-side metrics predict usable items. The three
verification scopes rarely flagged the same item, and part of that
divergence reflects threshold calibration. One construction defect moved
absolute scores by nearly twice a model gap that is not statistically
significant. Two working rules follow: report retrieval metrics but do not
optimize them, and give every benchmark one
verifier that reads the whole dataset.

Limitations: a single run per ablation condition; no ablation of the
sufficiency check, the three-way routing, or the mandatory edit;
item-level records for 16 of 55 batches; no token logs; no
pretraining-exposure test; and a single domain.

\section{Ethical Considerations}

All source documents are publicly released and unclassified, and every item
carries a classification field so that downstream users can verify this for
each item. Personal information is masked at preprocessing and again at
export. The seven experts gave informed consent, recorded by signature,
which covers the recording of their edits. We report the records
pseudonymously and as a property of the protocol, not of individuals.
Compensation was fixed in advance and did not depend on measured throughput.
Payment identifiers were purged after settlement. The benchmark evaluates
doctrinal knowledge and excludes targeting, weapons employment, and
operational planning. The commissioning organization's security officer
reviewed the delivered dataset against this restriction. The pipeline has no
domain-specific component beyond its thresholds and normalizers, and its
provenance and audit records are a safeguard only where someone is empowered
to audit. We therefore regard the dataset-level check and the provenance
disclosure as requirements of the method, not optional engineering. Two
risks remain even when the pipeline is used as intended. First, a benchmark
built from one organization's documents inherits the coverage gaps of those
documents, so a high score should not be read as competence beyond that
corpus. Second, the expert pool was small and drawn from one institution, so
the edit records and tags may carry that group's conventions. Users should
treat the benchmark as a corpus-specific audit instrument rather than as a
general certification.

\bibliographystyle{ACM-Reference-Format}
\bibliography{references}

@inproceedings{asai2024selfrag,
  title     = {{Self-RAG}: Learning to Retrieve, Generate, and Critique through Self-Reflection},
  author    = {Asai, Akari and Wu, Zeqiu and Wang, Yizhong and Sil, Avirup and Hajishirzi, Hannaneh},
  booktitle = {International Conference on Learning Representations (ICLR)},
  year      = {2024},
  note      = {arXiv:2310.11511}
}

@inproceedings{joren2025sufficient,
  title     = {Sufficient Context: A New Lens on Retrieval Augmented Generation Systems},
  author    = {Joren, Hailey and Zhang, Jianyi and Ferng, Chun-Sung and Juan, Da-Cheng and Taly, Ankur and Rashtchian, Cyrus},
  booktitle = {International Conference on Learning Representations (ICLR)},
  year      = {2025},
  note      = {arXiv:2411.06037}
}

@inproceedings{liu2023geval,
  title     = {{G-Eval}: {NLG} Evaluation using {GPT-4} with Better Human Alignment},
  author    = {Liu, Yang and Iter, Dan and Xu, Yichong and Wang, Shuohang and Xu, Ruochen and Zhu, Chenguang},
  booktitle = {Proceedings of EMNLP},
  year      = {2023},
  note      = {arXiv:2303.16634}
}

@inproceedings{zheng2023judge,
  title     = {Judging {LLM}-as-a-Judge with {MT-Bench} and Chatbot Arena},
  author    = {Zheng, Lianmin and Chiang, Wei-Lin and Sheng, Ying and Zhuang, Siyuan and Wu, Zhanghao and Zhuang, Yonghao and Lin, Zi and Li, Zhuohan and Li, Dacheng and Xing, Eric P. and Zhang, Hao and Gonzalez, Joseph E. and Stoica, Ion},
  booktitle = {Advances in Neural Information Processing Systems, Datasets and Benchmarks Track},
  year      = {2023},
  note      = {arXiv:2306.05685}
}

@inproceedings{hendrycks2021mmlu,
  title     = {Measuring Massive Multitask Language Understanding},
  author    = {Hendrycks, Dan and Burns, Collin and Basart, Steven and Zou, Andy and Mazeika, Mantas and Song, Dawn and Steinhardt, Jacob},
  booktitle = {International Conference on Learning Representations (ICLR)},
  year      = {2021},
  note      = {arXiv:2009.03300}
}

@inproceedings{carlini2019secretsharer,
  title     = {The Secret Sharer: Evaluating and Testing Unintended Memorization in Neural Networks},
  author    = {Carlini, Nicholas and Liu, Chang and Erlingsson, {\'U}lfar and Kos, Jernej and Song, Dawn},
  booktitle = {USENIX Security Symposium},
  year      = {2019},
  note      = {arXiv:1802.08232}
}

@inproceedings{sainz2023contamination,
  title     = {{NLP} Evaluation in Trouble: On the Need to Measure {LLM} Data Contamination for each Benchmark},
  author    = {Sainz, Oscar and Campos, Jon Ander and Garc{\'i}a-Ferrero, Iker and Etxaniz, Julen and de Lacalle, Oier Lopez and Agirre, Eneko},
  booktitle = {Findings of EMNLP},
  year      = {2023},
  note      = {arXiv:2310.18018}
}

@inproceedings{zheng2024selectionbias,
  title     = {Large Language Models Are Not Robust Multiple Choice Selectors},
  author    = {Zheng, Chujie and Zhou, Hao and Meng, Fandong and Zhou, Jie and Huang, Minlie},
  booktitle = {International Conference on Learning Representations (ICLR)},
  year      = {2024},
  note      = {arXiv:2309.03882}
}

@inproceedings{guha2023legalbench,
  title     = {{LegalBench}: A Collaboratively Built Benchmark for Measuring Legal Reasoning in Large Language Models},
  author    = {Guha, Neel and Nyarko, Julian and Ho, Daniel E. and R{\'e}, Christopher and Chilton, Adam and Narayana, Aditya and Chohlas-Wood, Alex and Peters, Austin and Waldon, Brandon and Rockmore, Daniel N. and others},
  booktitle = {Advances in Neural Information Processing Systems, Datasets and Benchmarks Track},
  year      = {2023},
  note      = {arXiv:2308.11462}
}

@inproceedings{bean2025construct,
  title     = {Measuring what Matters: Construct Validity in Large Language Model Benchmarks},
  author    = {Bean, Andrew M. and others},
  booktitle = {Advances in Neural Information Processing Systems, Datasets and Benchmarks Track},
  year      = {2025},
  note      = {arXiv:2511.04703}
}

@inproceedings{gema2024mmlu,
  title   = {Are We Done with {MMLU}?},
  author  = {Gema, Aryo Pradipta and Leang, Joshua Ong Jun and Hong, Giwon and Devoto, Alessio and Mancino, Alberto Carlo Maria and Saxena, Rohit and He, Xuanli and Zhao, Yu and Du, Xiaotang and Madani, Mohammad Reza Ghasemi and Barale, Claire and McHardy, Robert and Harris, Joshua and Kaddour, Jean and van Krieken, Emile and Minervini, Pasquale},
  booktitle = {Proceedings of NAACL},
  year    = {2025},
  note    = {arXiv:2406.04127}
}

@inproceedings{doan2026specialist,
  title     = {A Benchmark Construction and Evaluation Framework for Specialist Domains: Case Study on Defense-Related Documents},
  author    = {Doan, Bao Gia and Joshi, Aditya and Elinas, Pantelis and Bodhankar, Aarya and Leslie, Oscar and Marchant, Tom and Salim, Flora D.},
  booktitle = {Proceedings of the 2026 Conference on Empirical Methods in Natural Language Processing},
  address   = {Budapest, Hungary},
  publisher = {Association for Computational Linguistics},
  pages     = {21747--21775},
  year      = {2026},
  doi       = {10.18653/2026.emnlp-main.944},
  url       = {https://aclanthology.org/2026.emnlp-main.944/}
}

@inproceedings{filice2025datamorgana,
  title     = {Generating Diverse {Q\&A} Benchmarks for {RAG} Evaluation with {DataMorgana}},
  author    = {Filice, Simone and Horowitz, Guy and Carmel, David and Karnin, Zohar and Lewin-Eytan, Liane and Maarek, Yoelle},
  booktitle = {Proceedings of ACL: Industry Track},
  year      = {2025},
  note      = {arXiv:2501.12789}
}

@article{yuan2025benchmaker,
  title   = {{LLM}-Powered Benchmark Factory: Reliable, Generic, and Efficient},
  author  = {Yuan, Peiwen and Feng, Shaoxiong and Li, Yiwei and Wang, Xinglin and Zhang, Yueqi and Shi, Jiayi and Tan, Chuyi and Pan, Boyuan and Hu, Yao and Li, Kan},
  journal = {arXiv preprint arXiv:2502.01683},
  year    = {2025}
}

@inproceedings{saadfalcon2024ares,
  title     = {{ARES}: An Automated Evaluation Framework for Retrieval-Augmented Generation Systems},
  author    = {Saad-Falcon, Jon and Khattab, Omar and Potts, Christopher and Zaharia, Matei},
  booktitle = {Proceedings of NAACL},
  year      = {2024},
  note      = {arXiv:2311.09476}
}

@inproceedings{white2024livebench,
  title     = {{LiveBench}: A Challenging, Contamination-Limited {LLM} Benchmark},
  author    = {White, Colin and Dooley, Samuel and Roberts, Manley and Pal, Arka and Feuer, Benjamin and Jain, Siddhartha and Shwartz-Ziv, Ravid and Jain, Neel and Saifullah, Khalid and Dey, Sreemanti and others},
  booktitle = {International Conference on Learning Representations (ICLR)},
  year      = {2025},
  note      = {arXiv:2406.19314}
}

@article{chang2024survey,
  author    = {Chang, Yupeng and Wang, Xu and Wang, Jindong and Wu, Yuan and Yang, Linyi and Zhu, Kaijie and Chen, Hao and Yi, Xiaoyuan and Wang, Cunxiang and Wang, Yidong and Ye, Wei and Zhang, Yue and Chang, Yi and Yu, Philip S. and Yang, Qiang and Xie, Xing},
  title     = {A Survey on Evaluation of Large Language Models},
  journal   = {ACM Transactions on Intelligent Systems and Technology},
  volume    = {15},
  number    = {3},
  pages     = {1--45},
  year      = {2024},
  doi       = {10.1145/3641289}
}

@article{singhal2023clinical,
  author    = {Singhal, Karan and Azizi, Shekoofeh and Tu, Tao and Mahdavi, S. Sara and Wei, Jason and Chung, Hyung Won and Scales, Nathan and Tanwani, Ajay and Cole-Lewis, Heather and Pfohl, Stephen and others},
  title     = {Large Language Models Encode Clinical Knowledge},
  journal   = {Nature},
  volume    = {620},
  number    = {7972},
  pages     = {172--180},
  year      = {2023},
  doi       = {10.1038/s41586-023-06291-2}
}

@inproceedings{lin2025scirgen,
  title     = {{ScIRGen}: Synthesize Realistic and Large-Scale {RAG} Dataset for Scientific Research},
  author    = {Lin, Junyong and Dai, Lu and Han, Ruiqian and Sui, Yijie and Wang, Ruilin and Sun, Xingliang and Wu, Qinglin and Feng, Min and Liu, Hao and Xiong, Hui},
  booktitle = {Proceedings of the 31st ACM SIGKDD Conference on Knowledge Discovery and Data Mining (KDD)},
  year      = {2025},
  doi       = {10.1145/3711896.3737432}
}

@inproceedings{dewan2026true,
  title     = {{TRUE}: A Reproducible Framework for {LLM}-Driven Relevance Judgment in Information Retrieval},
  author    = {Dewan, Mouly and Liu, Jiqun and Shah, Chirag},
  booktitle = {Proceedings of the 19th ACM International Conference on Web Search and Data Mining (WSDM)},
  year      = {2026},
  doi       = {10.1145/3773966.3779397}
}

@inproceedings{malaviya2024expertqa,
  title     = {{ExpertQA}: Expert-Curated Questions and Attributed Answers},
  author    = {Malaviya, Chaitanya and Lee, Subin and Chen, Sihao and Sieber, Elizabeth and Yatskar, Mark and Roth, Dan},
  booktitle = {Proceedings of NAACL},
  year      = {2024},
  note      = {arXiv:2309.07852}
}

\end{document}